\documentclass[letterpaper]{article} 
\usepackage[preprint]{aaai2027} 
\usepackage[hyphens]{url} 
\usepackage{graphicx} 
\usepackage{natbib} 
\usepackage{caption} 
\usepackage{amsmath,amssymb}
\usepackage{booktabs}

\newcommand{\method}{AlignKV}

\title{\method{}: Exact Evidence Recovery via Future-Use Distillation and Block-Aligned KV Selection}
\author{Shanchen Pang, Junyi Li, Chenhao Zhang, Xiaojian Liao, and Meng Han}
\affiliations{}

\begin{document}

\maketitle

\begin{abstract}
KV cache compression reduces the memory footprint and memory-access overhead of long-context LLM inference while often preserving aggregate inference quality. Most existing methods rely on hand-crafted heuristics, such as accumulated attention scores or fixed positional rules, to estimate token importance and evict low-value tokens. However, our empirical analysis shows that token-level retention decisions can disrupt the continuity of critical evidence, leaving low-redundancy spans incomplete and often fragmented, coinciding with poor exact-recall performance. We refer to this structured failure mode as \emph{retention fragmentation} and construct Flag-in-Haystack, a diagnostic benchmark over contiguous low-redundancy spans, including UUIDs and Base64 strings, to measure exact recovery after cache eviction. We propose \method{}, which selects contiguous blocks as the primary retention unit and distills FullKV future-use attention into a lightweight 75{,}778-parameter block-aligned scorer coupled with fixed-budget structured selection. On Llama-3.1-8B-Instruct at $B=512$, \method{} attains 90.6\% (116/128) exact span recovery, approaching FullKV's 95.3\% (122/128) and far exceeding our matched heuristic control's 14.8\% (19/128; SnapKV: 9.4\%, 12/128). It also reaches 84.89 on the confirmatory RULER-Test split (vs.\ 72.22--76.03) and 47.70 on LongBench (vs.\ 47.67--47.82) against the three prespecified compressed comparators, with no detectable aggregate LongBench difference among the four methods. Ablations show that prompt negative log-likelihood is especially useful to the learned scorer for high-entropy strings such as UUIDs. Distilling future attention instead of using span labels gives its clearest benefit on the broader RULER task mix, not on Flag exact recovery.
\end{abstract}

\section{Introduction}
\label{sec:introduction}

Long-context capabilities extend large language models to document collections, code repositories, and long-horizon agent trajectories. However, the KV cache grows linearly with sequence length and can become the dominant memory bottleneck during inference~\cite{zhang_2023_h2o}. For Qwen3-32B~\cite{qwen_2025_qwen3_32b_modelcard}, for example, the BF16 prompt KV cache at batch size eight occupies 1.05$\times$ as much memory as the model weights at 32{,}768 tokens and 4.19$\times$ as much at 131{,}072 tokens.

\begin{figure}[t]
  \centering
  \includegraphics[width=\columnwidth]{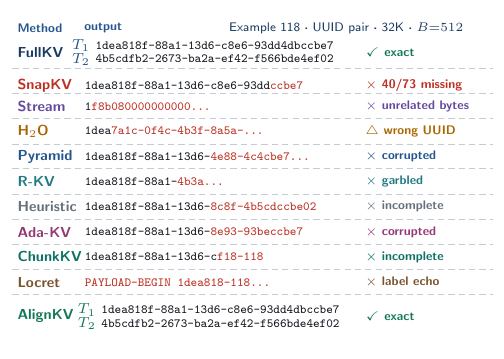}
  \caption{Flag-in-Haystack example 118 (32K, $B=512$). FullKV and \method{} recover both UUIDs exactly; all nine compressed comparators fail.}
  \label{fig:intro-fragmentation}
\end{figure}

To reduce this cost under a fixed cache budget, existing methods score which historical states should remain resident. Representative approaches use observation-window queries (SnapKV~\cite{li_2024_snapkv}), attention sinks together with a recent window (StreamingLLM~\cite{xiao_2024_efficient}), accumulated attention scores (H$_2$O~\cite{zhang_2023_h2o}), layer-wise pyramid budgets (PyramidKV~\cite{cai_2024_pyramidkv}), or a scorer trained to predict future attention (ForesightKV~\cite{dong_2026_foresightkv}). These methods perform well on aggregate long-context benchmarks such as LongBench and RULER. However, such aggregate scores do not directly isolate whether a low-redundancy contiguous span survives cache eviction intact.

This distinction is important for UUIDs, hashes, API keys, and other strings with little or no semantic redundancy. Correctly reproducing such a target typically requires that \emph{all} of its tokens remain available after eviction. Position-wise filtering may retain many individually high-scoring tokens without ensuring complete coverage of the original span. In agentic settings, these strings may serve as identifiers, credentials, or tool arguments, making exact character-level recovery directly consequential.

For a given layer--head pair, we say that a target is \emph{incompletely retained} when at least one of its tokenizer-aligned tokens is absent from that pair's cache. Among incomplete pairs, \emph{retention fragmentation} occurs when the surviving target tokens occupy at least two disconnected intervals in the original sequence. Incomplete retention can remove evidence required for verbatim reproduction, while fragmentation characterizes a structured pattern of such loss. In the measured example shown in Figure~\ref{fig:intro-fragmentation}, SnapKV's per-token retention rates range from 3\% to 67\% for target $T_1$, whereas \method{} retains every $T_1$ token in at least 99\% of layer--head pairs and reproduces the full two-UUID payload exactly.

To quantify this failure mode, we construct Flag-in-Haystack, a diagnostic benchmark for exact recovery after cache eviction. The benchmark contains the full Cartesian product of eight reversible encodings, four query forms, and four carriers, yielding 128 examples. Each example embeds a freshly sampled 256-bit high-entropy payload into approximately 32K tokens of natural language, code, tables, or logs. Insertion depth is balanced across eight levels.

To improve exact evidence recovery, we propose \method{}, a two-stage framework that is supervised offline and deployed online under a fixed cache budget. During offline training, \method{} distills future-use supervision from FullKV, using decoding-time attention from the uncompressed model to train a 75{,}778-parameter scorer that depends only on prompt-observable features. The scorer is trained with three block-level losses at the same granularity used by the online selector. During deployment, \method{} assigns integer budgets across heads while preserving the total budget of each layer, then performs anchor-protected whole-block selection and residual filling.

On Llama-3.1-8B-Instruct at $B=512$, \method{} achieves exact span recovery on 116 of 128 payloads (90.62\%) at 32K, compared with 19 of 128 for the matched heuristic control. It also achieves a macro-average score of 84.89 on the confirmatory RULER-Test split, compared with 72.22--76.03 for the three prespecified compressed comparators, and a score of 47.70 on LongBench, compared with 47.67--47.82. Thus, the improvement in exact recovery is obtained while maintaining comparable aggregate performance against those comparators in this evaluation setting.

Our contributions are threefold:
\begin{itemize}
    \item We identify and formalize \emph{incomplete retention} and its structured subtype, \emph{retention fragmentation}, in fixed-budget KV-cache compression, and show that aggregate long-context benchmarks can mask exact-recovery failures on low-redundancy evidence.

    \item We introduce Flag-in-Haystack, a controlled diagnostic benchmark for evaluating character-level recovery after KV-cache eviction.

    \item We propose and evaluate \method{} as a complete fixed-budget pipeline, combining FullKV-supervised block-aligned scoring, head-adaptive integer allocation, and exact-cardinality structured selection. At $B=512$, it substantially improves 32K exact recovery while remaining competitive on RULER-Test and LongBench, with the additional prefill TTFT reported explicitly.
\end{itemize}

\begin{figure}[t]
  \centering
  \includegraphics[width=\columnwidth]{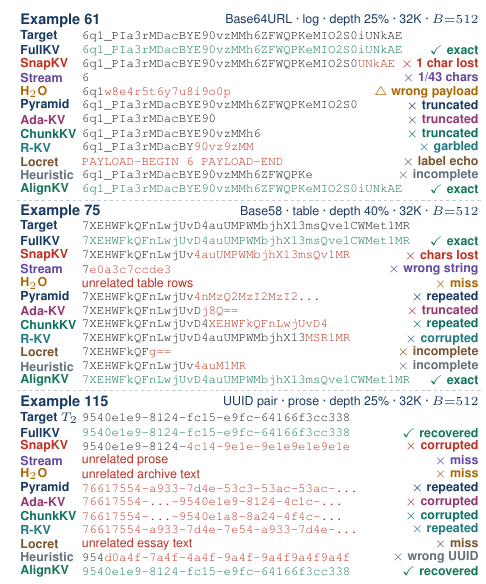}
  \caption{Frozen outputs on three Flag-in-Haystack cases (32K, $B=512$). FullKV and \method{} recover all targets; the nine compressed comparators fail. Checks mark exact output or full-span recovery.}
  \label{fig:case-study-example-118}
\end{figure}

Figure~\ref{fig:case-study-example-118} previews this pattern on three further cases before the full analysis in Section~\ref{sec:background-motivation}.

\section{Background and Motivation}
\label{sec:background-motivation}

\paragraph{KV-Cache Eviction.}
Fixed-budget eviction methods differ in their scoring signals, selection granularity, and allocation of capacity. Training-free methods retain attention sinks and recent tokens by positional prior (StreamingLLM), rank positions using accumulated, observation-window, or current decoding attention (H$_2$O, SnapKV, KeyFormer, and TOVA), or distribute capacity across layers and heads (PyramidKV and Ada-KV)~\cite{xiao_2024_efficient,zhang_2023_h2o,li_2024_snapkv,adnan_2024_keyformer,oren_2024_transformers,cai_2024_pyramidkv,feng_2025_adakv}. ChunkKV selects contiguous chunks to preserve structure, while R-KV additionally exploits cache redundancy~\cite{liu_2025_chunkkv,cai_2025_rkv}. Learned approaches instead estimate retention utility from offline trajectories: Locret and Judge~Q learn retaining heads or soft queries, KVP learns token rankings, LKV learns per-head budgets, and ForesightKV distills future attention into a lightweight scorer~\cite{huang_2025_locret,liu_2026_judgeq,moschella_2026_learning,zhou_2026_lkv,dong_2026_foresightkv}. Selecting chunks protects neighboring positions, but does not guarantee that an entire target survives. We study the role of learned scoring under this constraint. Representation-compression methods address a different axis: SemantiCache merges within-chunk clusters and KeepKV compensates for merging-induced attention perturbations~\cite{wu_2026_semanticache,tian_2026_keepkv}; they change how retained states are represented rather than which original positions remain. Because their outputs are not directly comparable subsets of prompt positions, the retention-geometry analysis below focuses on state-selection methods; unified end-to-end comparison with representation compression remains open. Within this state-selection setting, we observe a distinct failure mode: low-redundancy evidence can be only partially retained.

\begin{figure}[t]
  \centering
  \includegraphics[width=0.98\columnwidth]{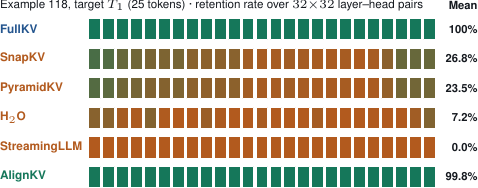}
  \caption{Token-wise physical retention of target $T_1$ in example 118 (32K, $B=512$), averaged over $32\times32$ layer--head pairs. These marginal rates do not show within-pair co-occurrence.}
  \label{fig:evidence-integrity-gap}
\end{figure}

\paragraph{Evidence Integrity under Fixed Budgets.}
Broad long-context benchmarks do not directly measure whether eviction preserves target-span completeness and connectivity~\cite{bai_2023_longbench,hsieh_2024_ruler}. At $B=512$ on Llama-3.1-8B-Instruct, SnapKV and R-KV trail FullKV by only 1.44 and 1.37 LongBench points, respectively. The corresponding 32K Flag-in-Haystack results diverge sharply: FullKV recovers 122/128 payloads (95.31\%), whereas SnapKV and R-KV recover only 12/128 (9.38\%; 9.84\% of FullKV's recovered count) and 18/128 (14.06\%; 14.75\% of FullKV's recovered count), and \method{} recovers 116/128 (90.62\%; 95.08\% of FullKV's recovered count). Figure~\ref{fig:evidence-integrity-gap} visualizes one measured example and is descriptive; it does not causally link a retention pattern to an individual output.

Can a larger budget restore exact recovery? On the matched case we tested, yes. For one 32K Base64 example (Figure~\ref{fig:base64-budget-case}), \method{} succeeds at the tested $B=128$, while SnapKV first succeeds at $B=3{,}786$. Across the seven reproducible comparators, transitions span $B=692$--$30{,}783$ ($5.4\times$--$240.5\times$), approaching the $B=31{,}936$ full prompt. Because lower budgets were not swept for \method{}, its $B=128$ point is an observed success rather than a localized minimum; all transitions are single-example diagnostics rather than population thresholds.

\begin{figure}[t]
  \centering
  \small
  \setlength{\tabcolsep}{4pt}
  \begin{tabular}{@{}lrr@{}}
    \toprule
    Method & First success $B$ & $B/128$ \\
    \midrule
    \method{}$^\dagger$ & 128 & 1.0$\times$ \\
    ChunkKV & 692 & 5.4$\times$ \\
    Heuristic & 1{,}759 & 13.7$\times$ \\
    SnapKV & 3{,}786 & 29.6$\times$ \\
    PyramidKV & 4{,}284 & 33.5$\times$ \\
    Ada-KV & 5{,}614 & 43.9$\times$ \\
    StreamingLLM & 12{,}839 & 100.3$\times$ \\
    H$_2$O & 30{,}783 & 240.5$\times$ \\
    FullKV & 31{,}936 & 249.5$\times$ \\
    \bottomrule
  \end{tabular}
  \caption{Single-case strict-exact budget transitions for a 43-character Base64 payload. $\dagger$: observed success; lower budgets were not swept.}
  \label{fig:base64-budget-case}
\end{figure}

\paragraph{Design Implication.}
We hypothesize that exact recovery of low-redundancy evidence is fundamentally conjunctive: omitting any required token can invalidate the target, whereas position-wise top-$k$ optimizes only marginal scores. Positional anchors cannot protect arbitrary mid-context spans, and head-wise allocation assigns capacity without enforcing joint survival. This mismatch motivates block-aligned FullKV supervision and structured fixed-budget selection. Section~\ref{sec:experiment-rq1-exact-retention} evaluates the associated scoring objectives and selector components in separate ablations.

\section{\method{}}
\label{sec:method}

\begin{figure*}[t]
  \centering
  \includegraphics[width=\textwidth]{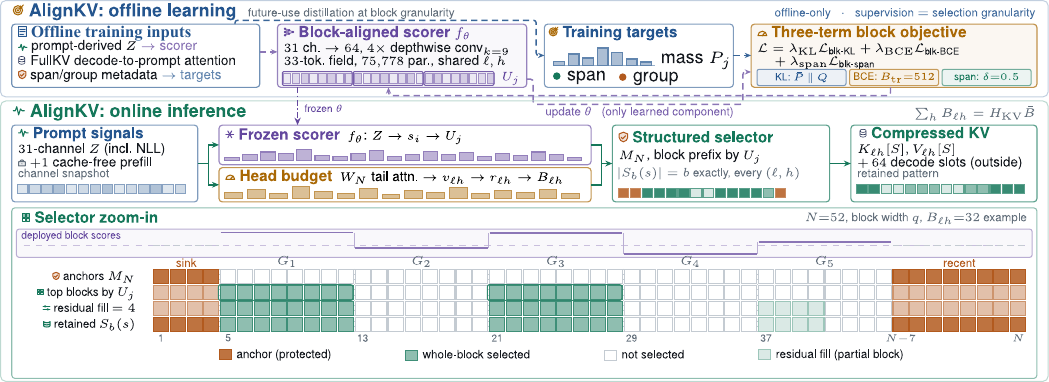}
  \caption{\method{} pipeline. Offline FullKV future-use supervision trains a block-aligned scorer; online prompt signals drive fixed-budget head allocation and anchor-protected block selection. The gray trace is schematic; selection uses only block-constant scores.}
  \label{fig:alignkv-overview}
\end{figure*}

Building on the evidence-integrity gap in Section~\ref{sec:background-motivation}, \method{} uses a two-stage pipeline (Figure~\ref{fig:alignkv-overview}): offline, a block-aligned scorer is supervised primarily with FullKV future-use trajectories, supplemented by task-constructed span and answer-group annotations; online, using only prompt-observable signals, it performs head-adaptive allocation, anchor protection, whole-block selection, and residual filling under a fixed per-layer budget.

\subsection{Problem Setup and Selection Invariants}
\label{sec:method_problem}

Let a prompt have length $N$ and a model have $H_{\mathrm{KV}}$ KV heads per layer. Given base budget $B$, set $\bar B=\min(B,N)$ and retain index sets $S_{\ell h}\subseteq[N]$. \method{} assigns integer head budgets $B_{\ell h}=|S_{\ell h}|$ under the fixed layer total
\begin{equation}
  \sum_{h=1}^{H_{\mathrm{KV}}}B_{\ell h}
  =H_{\mathrm{KV}}\bar B.
  \label{eq:alignkv_layer_budget}
\end{equation}
for prompt positions selected at prefill; decode-appended entries count separately (64 slots are initially reserved outside this budget, and the cache grows beyond them).

The mandatory set $M_N$ contains up to four sink-prefix and eight recent-suffix positions; it stabilizes attention but does not protect arbitrary mid-context evidence. The remaining interval is partitioned into contiguous width-$q$ blocks ($q=8$) $G_1,\ldots,G_J$ (the last may be shorter). For budget $b\geq|M_N|$, the selector must return $S\in\mathcal{A}_{N}(b)=\{S\subseteq[N]:M_N\subseteq S,\ |S|=b\}$.

\subsection{FullKV Future-Use Supervision}
\label{sec:method_oracle}

Offline training answers a question unobservable at deployment---which prompt positions the full model actually uses during generation. With $\mathcal{G}(h)$ the query heads mapped to KV head $h$, $T_r$ the decode queries of the $r$-th correct continuation, and $a^{(r)}_{\ell gti}$ the attention of query head $g$ at decode step $t$ on prompt position $i$,
\begin{equation}
  o^{(r)}_{\ell hi}
  =\sum_{t=1}^{T_r}\frac{1}{|\mathcal{G}(h)|}
   \sum_{g\in\mathcal{G}(h)}a^{(r)}_{\ell gti},
  \quad
  p^{(r)}_{\ell hi}
  =\frac{o^{(r)}_{\ell hi}}
  {\sum_{k=1}^{N}o^{(r)}_{\ell hk}}.
  \label{eq:alignkv_future_oracle}
\end{equation}
Gold answers use teacher forcing; otherwise FullKV generates the continuation. Equivalent continuations are normalized before averaging. Examples with $M_y$ coequal answers at prompt positions $A_m$ receive group balancing:
\begin{equation}
    p^{\mathrm{grp}}_i
      =\frac{1}{M_y}\sum_{m=1}^{M_y}
        \frac{\mathbb{1}[i\in A_m]}{|A_m|},\quad
    \widetilde p_i
      =(1-\rho)p_i+\rho\, p^{\mathrm{grp}}_i,
  \label{eq:alignkv_group_oracle}
\end{equation}
with fixed $\rho=0.25$ and $\widetilde p=p$ without group annotations. Span boundaries and answer-group positions come from task metadata. Future tokens, answers, metadata, and oracle outputs are offline-only; deployment sees none of them.

\subsection{Parameter-Light Block-Aligned Scorer}
\label{sec:method_scorer}

\paragraph{Feature channels.}
Each token--head row has 31 deterministic channels: five recent-attention summaries, ten position/structure/NLL features, eight fixed random key projections, and eight local context statistics. Channels are sanitized and standardized with frozen training statistics; none directly consumes token IDs, task labels, or answer metadata. All but prompt NLL reuse regular-prefill attention and KV tensors. The original implementation obtains NLL in an additional cache-free prefill. A single-pass alternative computes NLL from the prompt logits before compressing the temporarily retained K/V (Section~\ref{sec:experiment-rq3-cost-generalization}).

\paragraph{Network.}
The 75{,}778-parameter scorer projects $31\!\to\!64$, applies four residual width-9 depthwise-convolution blocks, and feeds token and block heads. Its 33-token receptive field is complemented by the structural channels. For encoded states $e_i$, it valid-count averages each block, $u_j=g_{\mathrm{blk}}(|G_j|^{-1}\sum_{i\in G_j}e_i)$, and sets $s_i=u_j/|G_j|$. Thus $\sum_{i\in G_j}s_i=u_j$, including for a final partial block. The deployed token scores come from the block head; the separate token head is used in ablations. This construction guarantees no particular span.

\subsection{Block-Level Supervision Objectives}
\label{sec:method_objective}

\method{} supervises the scorer at the same granularity used by the online selector. Here $p$ denotes the stored target: $\widetilde p$ for shards generated with answer-group balancing and the future-attention target otherwise. Let $J$ be the number of middle blocks, $P_j=\sum_{i\in G_j}p_i$ their target mass, and $U_j=\sum_{i\in G_j}s_i$ their predicted score. Mandatory positions are excluded from all three losses; the last partial block contains no padded target mass. For the forward KL, $\bar P=P/\sum_jP_j$ (uniform over $J$ blocks if the sum is zero) and $Q=\operatorname{softmax}(U)$, giving
\begin{equation}
  \mathcal{L}_{\mathrm{blk\text{-}KL}}
  =\sum_{j=1}^{J}\bar P_j\log\frac{\bar P_j}{Q_j}.
  \label{eq:alignkv_block_kl}
\end{equation}
At the training budget, let $K_{\mathrm{tr}}$ denote the block cutoff reachable through full-block selection plus residual filling; with $B_{\mathrm{tr}}=512$, 12 anchors, and $q=8$, $K_{\mathrm{tr}}=\lceil(512-12)/8\rceil=63$ on long prompts. The positive set is the nonzero support when smaller, otherwise the top $K_{\mathrm{tr}}$ blocks by $P_j$. $\mathcal{L}_{\mathrm{blk\text{-}BCE}}$ is class-balanced BCE over these labels; anchors and padding are excluded.

For annotated span blocks $A$ and background blocks $D$, let $\tau$ be the stop-gradient $\min(K_{\mathrm{tr}},|D|)$th-largest background logit. The span term is
\begin{equation}
  \mathcal{L}_{\mathrm{blk\text{-}span}}
  =\frac{1}{|A|}\sum_{j\in A}
    \operatorname{softplus}(\tau+\delta-U_j),
  \qquad \delta=0.5,
  \label{eq:alignkv_block_span}
\end{equation}
and is zero if $A$ or $D$ is empty. The block-family objective is
\begin{equation}
\begin{aligned}
\mathcal{L}_{\mathrm{block}}
={}&\lambda_{\mathrm{KL}}\mathcal{L}_{\mathrm{blk\text{-}KL}}\\
&+\lambda_{\mathrm{BCE}}\mathcal{L}_{\mathrm{blk\text{-}BCE}}
+\lambda_{\mathrm{span}}\mathcal{L}_{\mathrm{blk\text{-}span}}.
\end{aligned}
\label{eq:alignkv_total_loss}
\end{equation}
The fixed KL, BCE, and span loss weights are $(1,0.5,1)$, respectively. These are the only losses optimized during the final training stage that produces the primary checkpoint.

\subsection{Online Head Budgets and Structured Selection}
\label{sec:method_selection}

At deployment, head utility $v_{\ell h}$ is the attention mass received by the top-$\bar B$ positions under the last-$\min(32,N)$ queries. Raw budgets are proportional:
\begin{equation}
  r_{\ell h}=H_{\mathrm{KV}}\bar B\,
  \frac{v_{\ell h}}{\sum_{k}v_{\ell k}},
  \qquad
  B_{\ell h}=\operatorname{clip}(\lfloor r_{\ell h}\rfloor,b_{\min},b_{\max}),
  \label{eq:alignkv_raw_budget}
\end{equation}
with $b_{\min}=\min(\bar B,\lceil0.5\bar B\rceil)$ and $b_{\max}=\min(N,\max(\bar B,\lfloor2\bar B\rfloor))$. A deterministic utility-ordered residual correction restores Eq.~\eqref{eq:alignkv_layer_budget}; utility ties favor the lower head index. All evaluation budgets satisfy $b_{\min}\geq|M_N|$.

\paragraph{Block-First Selection.}
Dropping $(\ell,h)$, let $R_b=b-|M_N|$. Blocks are stably ranked by $U_j$; the selector takes the longest prefix whose actual lengths fit $R_b$, $P_b(s)=\bigcup_{t\leq k_b(s)}G_{\pi_s(t)}$, then fills the $R_b-|P_b(s)|$ residual slots by token score, giving $C_b(s)$.

The output $S_b(s)=M_N\cup P_b(s)\cup C_b(s)$ has disjoint components, so $S_b(s)\in\mathcal{A}_N(b)$ and preserves exact head and layer cardinality. The original Flag configuration also permits filling short gaps of up to eight positions by exchanging an equal number of isolated middle positions; RULER-Test disables these exchanges. Cardinality itself makes no quality guarantee.

\section{Experiments}
\label{sec:experiments}

We organize the experimental evidence around three questions: (RQ1) does \method{} improve end-to-end exact evidence recovery under fixed-budget eviction; (RQ2) does this improvement preserve general long-context quality; and (RQ3) what are the method's deployment cost and cross-model generalization properties?

\subsection{Experimental Setup}
\label{sec:experiment-setup}

\paragraph{Models and implementation.}
\method{} runs use H100~80GB PCIe GPUs (PyTorch~2.11, CUDA~13.0, BF16, SDPA, batch one, greedy decoding, seed~42). To accelerate evaluation, some non-\method{} runs used RTX~4090/5090 GPUs under CUDA~12.4 or 13.0. The host has two Intel Xeon Gold~6530 CPUs (64 physical cores, 128 threads), 251~GiB RAM, and 59~GiB swap, running Debian~13.6 (trixie) with Linux~5.10.0. The primary model is Llama-3.1-8B-Instruct~\cite{grattafiori_2024_llama3}; zero-shot transfer uses Qwen3-8B~\cite{yang_2025_qwen3} and Mistral-7B-Instruct-v0.2~\cite{jiang_2023_mistral7b,mistral_ai_2023_mistral_v02}, and a training-free matrix instead uses Qwen3-8B, Qwen2.5-7B-Instruct~\cite{qwen_2024_qwen25}, and Mistral-7B-Instruct-v0.3~\cite{mistral_ai_2024_mistral_v03}. Budget $B$ denotes the nominal prompt budget per head; decode positions count separately. For a prompt of length $N$, \method{} redistributes $H_{\mathrm{KV}}\min(B,N)$ slots among KV heads within each layer. Methods that allocate across layers, such as PyramidKV, need not preserve this per-layer total.

\paragraph{Benchmarks and metrics.}
Flag-in-Haystack is a post-freeze test of 128 fresh 256-bit payloads in 32K prompts, spanning the full Cartesian product of eight encodings, four carriers, and four query forms, with insertion depth balanced across eight levels. We report exact span recovery (ESR) and full-output character accuracy without answer extraction. The 8K RULER-Test confirmatory split contains 1{,}430 examples over 13 tasks (110/task) and provides the primary cross-backbone comparison in Table~\ref{tab:main-ruler}~\cite{hsieh_2024_ruler}. LongBench has all 16 English/code tasks (3{,}750 examples) with official metrics~\cite{bai_2023_longbench}. Scaling uses a separate RULER frontier set with 264 fixed examples per length--budget cell over 11 tasks; the cross-model subset has 71 examples over three retrieval tasks.

\paragraph{Training and checkpoint protocol.}
The 615-shard, 19-label pool contains 35 hexadecimal, 225 NIAH, 25 each of CWE/FWE/variable tracking, and 280 teacher-forced LongBench shards. Prompts span 1{,}565--32{,}024 tokens (median 7{,}915). Example-level splitting yields 400/215 train/validation shards and 6{,}144/1{,}536 balanced rows; CWE and multi-key UUID receive $3\times$ weight. The primary scorer is warm-started from the preceding full-objective checkpoint and retrained for 1{,}000 steps on the frozen seed-7241 row cache while optimizing only the three block-level losses in Section~\ref{sec:method_objective}. The validation deployment-proxy score, blind to Flag, RULER-Test, and LongBench outcomes, selects step 1{,}000 from $\{0,250,500,750,1{,}000\}$. The 21-condition hexadecimal grid is evaluated only as a post-selection diagnostic; fresh Flag payloads form the independent test. For the Qwen3 follow-up, \method{} is first retrained with a model-specific three-loss objective; a second matched retrain additionally length-normalizes seven context-dependent input channels before feature augmentation. We call these Qwen-retrain and Qwen-retrain+LN, respectively.

\paragraph{Baselines and reporting.}
Baselines are FullKV, SnapKV~\cite{li_2024_snapkv}, StreamingLLM~\cite{xiao_2024_efficient}, H$_2$O~\cite{zhang_2023_h2o}, PyramidKV~\cite{cai_2024_pyramidkv}, Ada-KV~\cite{feng_2025_adakv}, ChunkKV~\cite{liu_2025_chunkkv}, R-KV~\cite{cai_2025_rkv}, and Locret~\cite{huang_2025_locret}. The matched heuristic uses query-sum scores without prompt NLL and shares \method{}'s allocator, anchors, and selector. The three prespecified compressed comparators are SnapKV, R-KV, and this matched control; FullKV is the uncompressed reference, and the remaining baselines are descriptive. Confirmatory contrasts use task-stratified bootstrap intervals and 20{,}000 paired sign flips with Holm correction over four contrasts.

\subsection{RQ1: Does \method{} Improve Exact Evidence Recovery?}
\label{sec:experiment-rq1-exact-retention}
\label{sec:experiment-main-results}

\begin{table}[t]
  \centering
  \caption{Flag-in-Haystack exact recovery at $B=512$, by carrier (Pr., prose; Cd., code; Tb., table; Lg., log; $k$/32 per carrier) and overall (ESR out of 128; Char.\ is mean character accuracy). Bold: best compressed. Ada-KV, ChunkKV, and Locret are omitted here for space and reported in prose below.}
  \label{tab:main-flag}
  \resizebox{\columnwidth}{!}{%
  \begin{tabular}{@{}lrrrrrr@{}}
    \toprule
    Method & Pr. & Cd. & Tb. & Lg. & ESR & Char. \\
    \midrule
    \multicolumn{7}{@{}l}{\textbf{Llama-3.1-8B-Instruct}} \\
    FullKV & 29/32 & 31/32 & 30/32 & 32/32 & 122/128 & 81.36 \\
    SnapKV & 0/32 & 1/32 & 8/32 & 3/32 & 12/128 & 40.24 \\
    StreamingLLM & 4/32 & 4/32 & 4/32 & 4/32 & 16/128 & 12.31 \\
    H$_2$O & 0/32 & 0/32 & 0/32 & 0/32 & 0/128 & 3.41 \\
    PyramidKV & 0/32 & 2/32 & 6/32 & 2/32 & 10/128 & 38.03 \\
    R-KV & 1/32 & 2/32 & 11/32 & 4/32 & 18/128 & 41.88 \\
    Heuristic & 1/32 & 4/32 & 10/32 & 4/32 & 19/128 & 40.79 \\
    \midrule
    \method{} & \textbf{29/32} & \textbf{32/32} & \textbf{25/32} & \textbf{30/32} & \textbf{116/128} & \textbf{80.49} \\
    \midrule
    \multicolumn{7}{@{}l}{\textbf{Qwen3-8B (\method{}: Qwen-retrain)}} \\
    FullKV & 32/32 & 32/32 & 31/32 & 32/32 & 127/128 & 68.66 \\
    SnapKV & 1/32 & 1/32 & 1/32 & 0/32 & 3/128 & 27.69 \\
    StreamingLLM & 0/32 & 0/32 & 0/32 & 0/32 & 0/128 & 0.62 \\
    H$_2$O & 0/32 & 0/32 & 0/32 & 0/32 & 0/128 & 0.76 \\
    PyramidKV & 0/32 & 0/32 & 0/32 & 0/32 & 0/128 & 16.11 \\
    R-KV & 0/32 & 0/32 & 0/32 & 0/32 & 0/128 & 17.19 \\
    Heuristic & 0/32 & 0/32 & 0/32 & 0/32 & 0/128 & 16.68 \\
    \midrule
    \method{} & \textbf{25/32} & \textbf{32/32} & \textbf{28/32} & \textbf{30/32} & \textbf{115/128} & \textbf{65.75} \\
    \bottomrule
  \end{tabular}%
  }
\end{table}

\begin{table}[t]
  \centering
  \caption{RULER-Test and LongBench at $B=512$. LB: 16-task LongBench; RT: 13-task 8K RULER-Test macro; S-U/M-U: single- and multi-key UUID RULER-Test tasks. Bold: best compressed; dashes denote unrun cells. We did not include Locret in our confirmatory RULER-Test comparison.}
  \label{tab:main-ruler}
  \label{tab:main-longbench}
  \small
  \setlength{\tabcolsep}{8pt}
  \begin{tabular}{@{}lrrrr@{}}
    \toprule
    Method & LB & RT & S-U & M-U \\
    \midrule
    \multicolumn{5}{@{}l}{\textbf{Llama-3.1-8B-Instruct}} \\
    FullKV & 49.11 & 94.61 & 100.00 & 99.09 \\
    SnapKV & 47.67 & 72.22 & 8.18 & 0.00 \\
    StreamingLLM & 41.39 & 17.79 & 10.91 & 4.55 \\
    H$_2$O & 45.64 & 24.17 & 0.00 & 0.00 \\
    PyramidKV & 47.10 & 71.15 & 4.55 & 0.00 \\
    Ada-KV & 47.49 & 72.00 & 15.45 & 0.00 \\
    ChunkKV & 47.37 & 75.53 & 63.64 & 0.00 \\
    R-KV & 47.74 & 76.03 & 44.55 & 0.00 \\
    Heuristic & \textbf{47.82} & 75.89 & 48.18 & 0.91 \\
    \midrule
    \method{} & 47.70 & \textbf{84.89} & \textbf{95.45} & \textbf{50.00} \\
    \midrule
    \multicolumn{5}{@{}l}{\textbf{Qwen3-8B (\method{}: Qwen-retrain)}} \\
    FullKV & 48.93 & 91.61 & 100.00 & 90.91 \\
    SnapKV & \textbf{47.19} & 65.82 & 0.91 & 0.00 \\
    PyramidKV & 46.49 & 58.82 & 0.00 & 0.00 \\
    ChunkKV & 46.87 & 67.08 & 6.36 & 0.00 \\
    R-KV & 46.66 & \textbf{73.60} & \textbf{76.36} & 0.00 \\
    \midrule
    \method{} & 46.95 & 72.33 & 69.09 & \textbf{16.36} \\
    \bottomrule
  \end{tabular}
\end{table}

\begin{table}[t]
  \centering
  \caption{Single-request time to first token (TTFT) and decode rate on one H100 at $B=512$ for compressed methods. Rows within each group share a prompt and output length. Timings are medians (five runs for NIAH, three for Flag); parenthesized Flag TTFTs are from a separate memory-profiling run.}
  \label{tab:main-efficiency}
  \small
  \setlength{\tabcolsep}{4pt}
  \renewcommand{\arraystretch}{1.05}
  \begin{tabular}{@{}lrr@{}}
    \toprule
    Method & \shortstack{TTFT\\(s) $\downarrow$} & \shortstack{Decode\\(tok/s) $\uparrow$} \\
    \midrule
    \multicolumn{3}{@{}l}{\emph{Original NIAH: 32,622 input, 64 output tokens}} \\
    FullKV & 2.105 & 47.58 \\
    SnapKV & 2.171 & 45.66 \\
    R-KV & 7.058 & 51.23 \\
    Heuristic & 3.528 & 49.16 \\
    \method{} (two passes) & 4.949 & 48.22 \\
    \midrule
    \multicolumn{3}{@{}l}{\emph{Flag serving: 31,939 input, 256 output tokens}} \\
    FullKV & 2.070 (2.087) & 49.95 \\
    \method{} (single pass) & 2.730 (2.862) & 44.42 \\
    \method{} (single pass + host) & 2.829 (2.899) & 42.22 \\
    \bottomrule
  \end{tabular}
\end{table}

\paragraph{Exact span recovery.}
At $B=512$, \method{} recovers 116/128 Flag payloads (90.62\%), versus 19/128 (14.84\%) for the matched control, 26/128 for the best external training-free baseline (ChunkKV), and 122/128 for FullKV (Table~\ref{tab:main-flag}). Ada-KV and Locret recover 4/128 (30.96\% character accuracy) and 16/128 (20.12\%), respectively. The matched comparison holds head allocation and structured selection fixed. Replacing heuristic scores without prompt NLL by the full 31-input scorer raises ESR from 19/128 to 116/128 and character accuracy from 40.79\% to 80.49\%. Matched post-hoc retrains separate its inputs: on a separate sealed 352-example RULER diagnostic split, removing the five NLL-derived channels scores 83.05 and retaining only those channels scores 45.97, versus 85.45 with all inputs; their Flag ESR values are 55/128, 105/128, and 116/128, respectively. Thus, the 97-recovery full-versus-heuristic difference is a scoring-stack contrast, including the NLL-derived inputs, rather than a learned-scorer-only effect.

On Llama, \method{} succeeds across all factor slices (11--16 recoveries per encoding and 13--15 per depth), while the matched control peaks at 10/32 per carrier and StreamingLLM's 16 recoveries all occur at depth 0\%. Qwen-retrain nearly matches the Llama aggregate (115/128 versus 116/128); H$_2$O, PyramidKV, and the matched control recover 0/128 on Qwen3.

\paragraph{Mechanism.}
Historical objective ablations identify the block-loss family as the only family whose removal causes a large degradation under the frozen recipe, while matched block-only and full-objective retrains overlap across three seeds. Summing standardized prompt NLL within each width-eight block recovers 21/128 Flag targets, versus 105/128 for the learned NLL-only scorer with the same selector. In matched retrains with the same annotated samples, initialization, and 1{,}000 updates, future-attention and span targets yield the same mean Flag recovery across three seeds. Future-attention distillation instead improves performance on the broader RULER task mix. A separate comparison finds no consistent advantage for block-aligned losses over token losses.

In a replay over 128 prompts, 32 layers, and eight native KV heads, \method{} incompletely retains the target in 13.3\% of the 32{,}768 observations; 65.4\% of those incomplete observations are fragmented. These are within-cache measurements, not independent generation trials.

\paragraph{Learned comparators.}
Our LookaheadKV reimplementation~\cite{ahn_2026_lookaheadkv} uses the same source split as \method{} but skips training sequences longer than 8{,}192 tokens. Its 1{,}000 updates used 293 distinct rows from the 400-row training split. At $B=512$, it recovers 108/128 Flag targets and scores 85.34 on RULER-Test. A ForesightKV-style token scorer with the same inputs and future-use labels recovers 84/128. A separate Llama port of ForesightKV trained with its own inputs, labels, and supervised and GRPO objectives recovers 15/128. Without author weights, this is a result for the port, not a ranking against native ForesightKV.

\subsection{RQ2: Does Exact-Recovery Improvement Preserve General Quality?}
\label{sec:experiment-rq2-general-quality}
\label{sec:experiment-scaling}
\label{sec:experiment-frontier}

\paragraph{General long-context quality.}
On LongBench, \method{} scores 47.70 (95\% CI: 46.66--48.74), with no detectable difference from the three prespecified compressed comparators after Holm correction ($p=1$). It trails FullKV by 1.41 points (95\% CI: 1.04--1.78). The 615-shard training pool (Section~\ref{sec:experiment-setup}) includes 280 of these 3{,}750 LongBench rows; excluding them does not lower the score (47.71, versus 47.70 on the full set). This checks the effect of the known duplicate rows.

On RULER-Test, \method{} reaches 84.89 (95\% CI: 83.65--86.12). It exceeds SnapKV by 12.67 points (95\% CI: 11.48--13.85), R-KV by 8.86 points (95\% CI: 7.66--10.08), and the heuristic control by 9.00 points (95\% CI: 7.71--10.28); all three comparisons remain significant after Holm correction ($p=2.0\times10^{-4}$). \method{} trails FullKV by 9.72 points (95\% CI: 8.70--10.76). Its 95.45 single-UUID and 50.00 multi-key UUID scores exceed the other compressed methods' respective maxima of 63.64 and 4.55.

Excluding the two UUID tasks, the 11-task macro is 87.10 for \method{}, 85.80 for R-KV, and 84.60 for SnapKV. Most of the overall gain over R-KV thus comes from UUID retrieval. Eleven RULER-Test tasks share a family with training; the recorded FWE training and test rows are distinct but come from the same seed-42 stream.

\paragraph{Ordinary evidence and multi-step reasoning.}
With 32 competing records per 8K prompt, \method{} recovers 31/64 ordinary names, citations, facts, or code fragments (FullKV: 33; SnapKV: 20). For known formats, direct extraction is a strong alternative: a rule-based store retrieves 127/128 Flag targets but extracts no candidates for RULER QA or variable tracking. For MathHay~\cite{wang_2024_mathhay}, we reconstruct 32K prompts for all 602 questions in the authors' March--September 2024 release. We score only the final numeric answer, without a model judge: \method{} solves 40/602 questions (SnapKV: 42; FullKV: 189). Its trailing attention window reads the output schema rather than the question. A separate same-weight policy that scores from the question and allocates half the remaining budget to related passages solves 13/84 held-out cases versus 3/84 for the original selector.

\begin{figure}[t]
  \centering
  \includegraphics[width=\columnwidth]{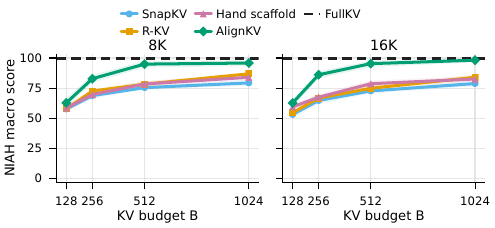}
  \caption{NIAH budget frontier for Llama-3.1-8B-Instruct at 8K and 16K (8-task macro; 95\% bootstrap CIs).}
  \label{fig:niah-budget-frontier}
\end{figure}

On Llama-3.1-8B-Instruct, \method{} leads the best of SnapKV, R-KV, and the matched heuristic control across four budgets on the eight-task NIAH macro by 4.30--16.54 points at 8K and 3.26--18.62 at 16K (Figure~\ref{fig:niah-budget-frontier}), and on the 11-task RULER-frontier macro at 8K and 16K (Table~\ref{tab:frontier-short}).

\begin{table}[t]
  \centering
  \caption{Llama-3.1-8B-Instruct RULER-frontier scaling: \method{}/best of SnapKV, R-KV, and Heuristic (264 examples/cell; 11-task macro).}
  \label{tab:frontier-short}
  \small
  \setlength{\tabcolsep}{3pt}
  \begin{tabular}{@{}crrrr@{}}
    \toprule
    Length & $B=128$ & $B=256$ & $B=512$ & $B=1024$ \\
    \midrule
    8K & \textbf{53.21}/50.27 & \textbf{76.68}/68.62 & \textbf{89.39}/76.17 & \textbf{93.78}/85.42 \\
    16K & \textbf{56.74}/54.27 & \textbf{80.45}/66.04 & \textbf{88.89}/76.05 & \textbf{93.19}/80.98 \\
    \bottomrule
  \end{tabular}
\end{table}

\subsection{RQ3: What Are the Method's Cost and Generalization Properties?}
\label{sec:experiment-rq3-cost-generalization}
\label{sec:experiment-transfer}
\label{sec:experiment-qwen3-retraining}
\label{sec:experiment-analysis}
\label{sec:experiment-ablation}
\label{sec:experiment-loss-ablation}

\paragraph{Deployment cost.}
The original two-pass implementation computed prompt NLL in a separate prefill. The single-pass implementation obtains NLL from the same prefill that produces K/V. On the 31,939-token Flag prompt, median TTFT was 2.730\,s for all-GPU \method{} and 2.070\,s for FullKV (Table~\ref{tab:main-efficiency}).

\paragraph{Concurrent throughput.}
Table~\ref{tab:serving-cost} reports aggregate throughput when equal-length requests arrive together, prefill one at a time, and decode as a batch. At eight streams and 256 output tokens per request, all-GPU \method{} decodes $2.95\times$ as fast as FullKV, but the end-to-end gain is $1.24\times$ after including prefill, compression, and packing. FullKV is faster end to end for a single request and for 64-token outputs at every shared stream count tested.

\begin{table*}[t]
  \centering
  \caption{Serving Llama-3.1-8B-Instruct on one H100 80\,GB PCIe with 31,939-token Flag prompts and $B=512$ for \method{}. Output is tokens per request; rates are aggregate tokens/s (one warm-up, median of three timed runs). FullKV and \method{} keep all K/V on the GPU; +Host stages only temporary prefill K/V on the CPU. Process memory is the per-process GPU peak sampled by NVML in a separate run, a lower bound on the instantaneous peak. OOM occurred during admission, before decoding.}
  \label{tab:serving-cost}
  \small\setlength{\tabcolsep}{4pt}
  \begin{tabular}{@{}rrrrrrrrrrr@{}}
    \toprule
    & & \multicolumn{3}{c}{End-to-end (tok/s)} & \multicolumn{3}{c}{Decode only (tok/s)} & \multicolumn{3}{c}{Process peak (GiB)} \\
    \cmidrule(lr){3-5}\cmidrule(lr){6-8}\cmidrule(l){9-11}
    Streams & Output & FullKV & \method{} & +Host & FullKV & \method{} & +Host & FullKV & \method{} & +Host \\
    \midrule
    1  & 64  & 17.93 & 15.50 & 15.33 & 42.7  & 46.1  & 46.7  & 23.42 & 22.05 & 19.50 \\
    2  & 64  & 21.27 & 18.78 & 18.43 & 71.1  & 100.5 & 99.9  & 27.32 & 22.21 & 20.20 \\
    4  & 64  & 22.78 & 20.93 & 20.30 & 96.3  & 201.3 & 197.7 & 35.18 & 22.33 & 20.51 \\
    8  & 64  & 23.92 & 21.56 & 21.16 & 115.0 & 355.8 & 356.7 & 56.08 & 22.94 & 20.78 \\
    16 & 64  & OOM   & 22.14 & 21.57 & ---   & 516.5 & 522.3 & ---   & 23.62 & 21.44 \\
    \midrule
    1  & 256 & 35.52 & 30.11 & 28.85 & 50.0  & 44.4  & 42.2  & 23.43 & 22.07 & 19.89 \\
    2  & 256 & 45.73 & 48.02 & 46.16 & 73.6  & 99.9  & 94.7  & 27.34 & 22.23 & 20.22 \\
    4  & 256 & 53.29 & 62.87 & 61.58 & 96.3  & 200.2 & 196.3 & 35.19 & 22.36 & 20.53 \\
    8  & 256 & 58.66 & 72.95 & 71.26 & 114.9 & 338.8 & 340.2 & 56.09 & 22.96 & 20.92 \\
    16 & 256 & OOM   & 77.73 & 75.84 & ---   & 496.7 & 489.8 & ---   & 23.64 & 21.46 \\
    \bottomrule
  \end{tabular}
\end{table*}

\paragraph{GPU memory and capacity.}
Each compact request retains 64\,MiB of valid prompt K/V, versus 3.90\,GiB for FullKV. Physical cache storage was below 80\,MiB per request in the unbatched Flag evaluation; packing eight requests for batched decode used 107.9\,MiB per request including padding. At eight streams and 256 output tokens, the sampled \emph{process} peak fell from 56.09 to 22.96\,GiB (59\%) without host offload. Staging 3.90\,GiB of temporary K/V per admission on the host lowered it to 20.92\,GiB, at slightly lower end-to-end throughput. At 16 streams, all-GPU \method{} completed the workload while FullKV ran out of memory. On the full Flag test, single-pass \method{} recovered 116/128 targets at both one and 16 streams.

A separate capacity test with 31,934--31,940-token prompts and 256 output tokens completed 256 requests in one batch both with and without offload; both modes ran out of memory while packing 512. These are tested capacities, not an exact maximum or a throughput comparison: the capacity runs used one trial, and FullKV was not tested on this mixed-length workload.

\paragraph{Cross-backbone trade-off.}
On Llama, \method{} is within 0.12 LongBench points of the best compressed comparator and 1.41 points of FullKV while leading the training-free baselines in the main comparison by at least 90 Flag recoveries. On Qwen3, Qwen-retrain reaches 46.95 LongBench and 115/128 Flag ESR; R-KV slightly leads RULER-Test (73.60 vs.\ 72.33) but recovers 0/128 Flag payloads (Tables~\ref{tab:main-flag} and~\ref{tab:main-ruler}).

\paragraph{Auxiliary: cost of generalization without retraining.}
The frozen Llama scorer reaches 56/128 Flag ESR on Mistral-v0.2 and 77/128 on Qwen3, versus FullKV's 119/128 and 127/128. On Qwen3, where a matched SnapKV Flag arm is available, SnapKV recovers only 3/128; no corresponding Mistral-v0.2 SnapKV arm was run. Zero-shot transfer is therefore unreliable on the tested backbones, while model-specific adaptation is effective on Qwen3.

\paragraph{Qwen3-8B retraining and length extrapolation.}
\label{sec:experiment-qwen3-retraining-detail}
On 24-example-per-length NIAH scans, Qwen-retrain and Qwen-retrain+LN both reach 100.00 at 8K; length normalization raises 16K performance from 12.50 to 100.00 without adding 16K training examples. Results beyond this tested range are not claimed.

\section{Discussion and Conclusion}
\label{sec:discussion-conclusion}

The results separate aggregate long-context quality from evidence integrity: similar LongBench scores do not imply that low-redundancy spans survive eviction intact. The two signals serve different purposes: learned use of prompt NLL helps recover high-entropy evidence, while future-attention supervision is more useful on the broader RULER tasks.

\paragraph{Limitations.}
\label{sec:experiment-limitations}
Zero-shot transfer was unreliable on the tested Mistral and Qwen backbones, although model-specific adaptation was effective on Qwen3; the primary scorer and formal contrasts center on Llama-3.1-8B-Instruct. Even single-pass compression increases TTFT relative to FullKV; its end-to-end benefit depends on concurrency and output length.

\paragraph{Writing assistance.} A generative language model assisted in editing the English prose of this revision.

\bibliography{references}

@article{yang_2025_qwen3,
  author = {Yang, An and Li, Anfeng and Yang, Baosong and Zhang, Beichen and Hui, Binyuan and Zheng, Bo and Yu, Bowen and Gao, Chang and Huang, Chengen and Lv, Chenxu and others},
  title = {{Qwen3} Technical Report},
  journal = {arXiv preprint arXiv:2505.09388},
  year = {2025},
  eprint = {2505.09388},
  archivePrefix = {arXiv},
  primaryClass = {cs.CL},
  doi = {10.48550/arXiv.2505.09388},
  url = {https://arxiv.org/abs/2505.09388}
}

@misc{qwen_2025_qwen3_32b_modelcard,
  author = {{Qwen Team}},
  title = {{Qwen3-32B}},
  year = {2025},
  howpublished = {Hugging Face model card and configuration, \url{https://huggingface.co/Qwen/Qwen3-32B}},
  note = {Accessed 2026-07-26},
  url = {https://huggingface.co/Qwen/Qwen3-32B}
}

@inproceedings{xiao_2024_efficient,
  author = {Xiao, Guangxuan and Tian, Yuandong and Chen, Beidi and Han, Song and Lewis, Mike},
  title = {Efficient Streaming Language Models with Attention Sinks},
  booktitle = {The Twelfth International Conference on Learning Representations},
  year = {2024},
  eprint = {2309.17453},
  archivePrefix = {arXiv},
  primaryClass = {cs.CL},
  url = {https://openreview.net/forum?id=NG7sS51zVF}
}

@inproceedings{zhang_2023_h2o,
  author = {Zhang, Zhenyu and Sheng, Ying and Zhou, Tianyi and Chen, Tianlong and Zheng, Lianmin and Cai, Ruisi and Song, Zhao and Tian, Yuandong and R{\'e}, Christopher and Barrett, Clark and Wang, Zhangyang and Chen, Beidi},
  title = {{H$_2$O}: Heavy-Hitter Oracle for Efficient Generative Inference of Large Language Models},
  booktitle = {Advances in Neural Information Processing Systems},
  volume = {36},
  pages = {34661--34710},
  publisher = {Curran Associates, Inc.},
  year = {2023},
  doi = {10.52202/075280-1506},
  eprint = {2306.14048},
  archivePrefix = {arXiv},
  primaryClass = {cs.LG},
  url = {https://proceedings.neurips.cc/paper_files/paper/2023/hash/6ceefa7b15572587b78ecfcebb2827f8-Abstract-Conference.html}
}

@inproceedings{li_2024_snapkv,
  author = {Li, Yuhong and Huang, Yingbing and Yang, Bowen and Venkitesh, Bharat and Locatelli, Acyr and Ye, Hanchen and Cai, Tianle and Lewis, Patrick and Chen, Deming},
  title = {{SnapKV}: {LLM} Knows What You are Looking for Before Generation},
  booktitle = {Advances in Neural Information Processing Systems},
  volume = {37},
  pages = {22947--22970},
  publisher = {Curran Associates, Inc.},
  year = {2024},
  doi = {10.52202/079017-0722},
  eprint = {2404.14469},
  archivePrefix = {arXiv},
  primaryClass = {cs.CL},
  url = {https://proceedings.neurips.cc/paper_files/paper/2024/hash/28ab418242603e0f7323e54185d19bde-Abstract-Conference.html}
}

@inproceedings{cai_2024_pyramidkv,
  author = {Cai, Zefan and Zhang, Yichi and Gao, Bofei and Liu, Yuliang and Li, Yucheng and Liu, Tianyu and Lu, Keming and Xiong, Wayne and Dong, Yue and Hu, Junjie and Xiao, Wen},
  title = {{PyramidKV}: Dynamic {KV} Cache Compression based on Pyramidal Information Funneling},
  booktitle = {Proceedings of the Second Conference on Language Modeling},
  year = {2025},
  eprint = {2406.02069},
  archivePrefix = {arXiv},
  primaryClass = {cs.CL},
  url = {https://openreview.net/forum?id=ayi7qezU87}
}

@inproceedings{adnan_2024_keyformer,
  author = {Adnan, Muhammad and Arunkumar, Akhil and Jain, Gaurav and Nair, Prashant J. and Soloveychik, Ilya and Kamath, Purushotham},
  title = {{KeyFormer}: {KV} Cache Reduction through Key Tokens Selection for Efficient Generative Inference},
  booktitle = {Proceedings of Machine Learning and Systems},
  editor = {Gibbons, Phillip B. and Pekhimenko, Gennady and De Sa, Christopher},
  volume = {6},
  pages = {114--127},
  year = {2024},
  url = {https://proceedings.mlsys.org/paper_files/paper/2024/hash/48fecef47b19fe501d27d338b6d52582-Abstract-Conference.html}
}

@inproceedings{oren_2024_transformers,
  author = {Oren, Matanel and Hassid, Michael and Yarden, Nir and Adi, Yossi and Schwartz, Roy},
  title = {Transformers Are Multi-State {RNNs}},
  booktitle = {Proceedings of the 2024 Conference on Empirical Methods in Natural Language Processing},
  editor = {Al-Onaizan, Yaser and Bansal, Mohit and Chen, Yun-Nung},
  address = {Miami, Florida, USA},
  publisher = {Association for Computational Linguistics},
  pages = {18724--18741},
  year = {2024},
  doi = {10.18653/v1/2024.emnlp-main.1043},
  url = {https://aclanthology.org/2024.emnlp-main.1043/}
}

@article{huang_2025_locret,
  author = {Huang, Yuxiang and Yuan, Binhang and Han, Xu and Xiao, Chaojun and Liu, Zhiyuan},
  title = {{Locret}: Enhancing Eviction in Long-Context {LLM} Inference with Trained Retaining Heads on Consumer-Grade Devices},
  journal = {Transactions on Machine Learning Research},
  issn = {2835-8856},
  year = {2025},
  eprint = {2410.01805},
  archivePrefix = {arXiv},
  primaryClass = {cs.CL},
  url = {https://openreview.net/forum?id=YPVBCTBqHE}
}

@article{liu_2026_judgeq,
  author = {Liu, Yijun and Wang, Yixuan and Xu, Yuzhuang and Ji, Shiyu and Xu, Yang and Zhu, Qingfu and Che, Wanxiang},
  title = {{Judge Q}: Trainable Queries for Optimized Information Retention in {KV} Cache Eviction},
  journal = {Proceedings of the AAAI Conference on Artificial Intelligence},
  volume = {40},
  number = {38},
  pages = {32240--32248},
  year = {2026},
  eprint = {2509.10798},
  archivePrefix = {arXiv},
  primaryClass = {cs.CL},
  doi = {10.1609/aaai.v40i38.40497},
  url = {https://ojs.aaai.org/index.php/AAAI/article/view/40497}
}

@inproceedings{moschella_2026_learning,
  author = {Moschella, Luca and Manduchi, Laura and Sener, Ozan},
  title = {Learning to Evict from Key-Value Cache},
  booktitle = {Proceedings of the 43rd International Conference on Machine Learning},
  volume = {306},
  series = {Proceedings of Machine Learning Research},
  pages = {90470--90496},
  publisher = {PMLR},
  year = {2026},
  eprint = {2602.10238},
  archivePrefix = {arXiv},
  primaryClass = {cs.CL},
  url = {https://proceedings.mlr.press/v306/moschella26a.html}
}

@inproceedings{dong_2026_foresightkv,
  author = {Dong, Zican and Liu, Peiyu and Li, Junyi and Chen, Zhipeng and Peng, Han and Wang, Shuo and Zhao, Wayne Xin},
  title = {{ForesightKV}: Optimizing {KV} Cache Eviction for Reasoning Models by Learning Long-Term Contribution},
  booktitle = {Proceedings of the 43rd International Conference on Machine Learning},
  volume = {306},
  series = {Proceedings of Machine Learning Research},
  pages = {25944--25963},
  publisher = {PMLR},
  year = {2026},
  eprint = {2602.03203},
  archivePrefix = {arXiv},
  primaryClass = {cs.CL},
  url = {https://proceedings.mlr.press/v306/dong26h.html}
}

@inproceedings{ahn_2026_lookaheadkv,
  author = {Ahn, Jinwoo and Seong, Ingyu and Kedia, Akhil and Kim, Junhan and Jang, Hyemi and Lee, Kangwook and Jeon, Yongkweon},
  title = {{LookaheadKV}: Fast and Accurate {KV} Cache Eviction by Glimpsing into the Future without Generation},
  booktitle = {International Conference on Learning Representations},
  volume = {2026},
  pages = {71406--71430},
  year = {2026},
  url = {https://proceedings.iclr.cc/paper_files/paper/2026/hash/746222c1871d3fa7a94bdacabc34e26c-Abstract-Conference.html}
}

@article{wang_2024_mathhay,
  author = {Wang, Lei and Dong, Shan and Xu, Yuhui and Dong, Hanze and Wang, Yalu and Saha, Amrita and Lim, Ee-Peng and Xiong, Caiming and Sahoo, Doyen},
  title = {{MathHay}: An Automated Benchmark for Long-Context Mathematical Reasoning in {LLMs}},
  journal = {arXiv preprint arXiv:2410.04698},
  year = {2024},
  url = {https://arxiv.org/abs/2410.04698}
}

@article{tian_2026_keepkv,
  author = {Tian, Yuxuan and Wang, Zihan and Peng, Yebo and Yuan, Aomufei and Wang, Zhiming and Yi, Bairen and Liu, Xin and Cui, Yong and Yang, Tong},
  title = {{KeepKV}: Achieving Periodic Lossless {KV} Cache Compression for Efficient {LLM} Inference},
  journal = {Proceedings of the AAAI Conference on Artificial Intelligence},
  volume = {40},
  number = {39},
  pages = {33259--33267},
  year = {2026},
  eprint = {2504.09936},
  archivePrefix = {arXiv},
  primaryClass = {cs.LG},
  doi = {10.1609/aaai.v40i39.40611},
  url = {https://ojs.aaai.org/index.php/AAAI/article/view/40611}
}

@inproceedings{bai_2023_longbench,
  author = {Bai, Yushi and Lv, Xin and Zhang, Jiajie and Lyu, Hongchang and Tang, Jiankai and Huang, Zhidian and Du, Zhengxiao and Liu, Xiao and Zeng, Aohan and Hou, Lei and Dong, Yuxiao and Tang, Jie and Li, Juanzi},
  title = {{LongBench}: A Bilingual, Multitask Benchmark for Long Context Understanding},
  booktitle = {Proceedings of the 62nd Annual Meeting of the Association for Computational Linguistics (Volume 1: Long Papers)},
  pages = {3119--3137},
  year = {2024},
  publisher = {Association for Computational Linguistics},
  doi = {10.18653/v1/2024.acl-long.172},
  eprint = {2308.14508},
  archivePrefix = {arXiv},
  primaryClass = {cs.CL},
  url = {https://aclanthology.org/2024.acl-long.172/}
}

@inproceedings{hsieh_2024_ruler,
  author = {Hsieh, Cheng-Ping and Sun, Simeng and Kriman, Samuel and Acharya, Shantanu and Rekesh, Dima and Jia, Fei and Zhang, Yang and Ginsburg, Boris},
  title = {{RULER}: What's the Real Context Size of Your Long-Context Language Models?},
  booktitle = {Proceedings of the First Conference on Language Modeling},
  year = {2024},
  eprint = {2404.06654},
  archivePrefix = {arXiv},
  primaryClass = {cs.CL},
  url = {https://openreview.net/forum?id=kIoBbc76Sy}
}

@inproceedings{cai_2025_rkv,
  author = {Cai, Zefan and Xiao, Wen and Sun, Hanshi and Luo, Cheng and Zhang, Yikai and Wan, Ke and Li, Yucheng and Zhou, Yeyang and Chang, Li-Wen and Gu, Jiuxiang and Dong, Zhen and Anandkumar, Anima and Asi, Abedelkadir and Hu, Junjie},
  title = {{R-KV}: Redundancy-aware {KV} Cache Compression for Reasoning Models},
  booktitle = {Advances in Neural Information Processing Systems},
  volume = {38},
  pages = {60980--61005},
  publisher = {Curran Associates, Inc.},
  year = {2025},
  eprint = {2505.24133},
  archivePrefix = {arXiv},
  primaryClass = {cs.CL},
  url = {https://proceedings.neurips.cc/paper_files/paper/2025/hash/57e0358aed314784cad14a26e1eba642-Abstract-Conference.html}
}

@inproceedings{liu_2025_chunkkv,
  author = {Liu, Xiang and Tang, Zhenheng and Dong, Peijie and Li, Zeyu and Liu, Yue and Li, Bo and Hu, Xuming and Chu, Xiaowen},
  title = {{ChunkKV}: Semantic-Preserving {KV} Cache Compression for Efficient Long-Context {LLM} Inference},
  booktitle = {Advances in Neural Information Processing Systems},
  volume = {38},
  pages = {28728--28778},
  publisher = {Curran Associates, Inc.},
  year = {2025},
  eprint = {2502.00299},
  archivePrefix = {arXiv},
  primaryClass = {cs.CL},
  url = {https://proceedings.neurips.cc/paper_files/paper/2025/hash/2987f911151b39cd3a1761e212319e8e-Abstract-Conference.html}
}

@inproceedings{feng_2025_adakv,
  author = {Feng, Yuan and Lv, Junlin and Cao, Yukun and Xie, Xike and Zhou, S. Kevin},
  title = {{Ada-KV}: Optimizing {KV} Cache Eviction by Adaptive Budget Allocation for Efficient {LLM} Inference},
  booktitle = {Advances in Neural Information Processing Systems},
  volume = {38},
  pages = {113152--113188},
  publisher = {Curran Associates, Inc.},
  year = {2025},
  eprint = {2407.11550},
  archivePrefix = {arXiv},
  primaryClass = {cs.CL},
  url = {https://proceedings.neurips.cc/paper_files/paper/2025/hash/a40ff56daab9f4808b1e18350c8a11ce-Abstract-Conference.html}
}

@article{wu_2026_semanticache,
  author = {Wu, Shunlong and Lin, Hai and Chen, Shaoshen and Lu, Tingwei and Zeng, Yongqin and Zhan, Shaoxiong and Zheng, Hai-Tao and Kim, Hong-Gee},
  title = {{SemantiCache}: Efficient {KV} Cache Compression via Semantic Chunking and Clustered Merging},
  journal = {arXiv preprint arXiv:2603.14303},
  year = {2026},
  eprint = {2603.14303},
  archivePrefix = {arXiv},
  primaryClass = {cs.CL},
  doi = {10.48550/arXiv.2603.14303},
  url = {https://arxiv.org/abs/2603.14303}
}

@inproceedings{zhou_2026_lkv,
  author = {Zhou, Enshuai and Hao, Yifan and Wang, Chao and Zhang, Rui and Huang, Di and Guo, Jiaming and Hu, Xing and Du, Zidong and Guo, Qi and Chen, Yunji},
  title = {{LKV}: End-to-End Learning of Head-wise Budgets and Token Selection for {LLM} {KV} Cache Eviction},
  booktitle = {Proceedings of the 2026 Conference on Empirical Methods in Natural Language Processing},
  pages = {27116--27133},
  publisher = {Association for Computational Linguistics},
  year = {2026},
  eprint = {2605.06676},
  archivePrefix = {arXiv},
  primaryClass = {cs.LG},
  doi = {10.18653/2026.emnlp-main.1183},
  url = {https://aclanthology.org/2026.emnlp-main.1183/}
}

@article{grattafiori_2024_llama3,
  author = {Grattafiori, Aaron and Dubey, Abhimanyu and Jauhri, Abhinav and others},
  title = {The {Llama 3} Herd of Models},
  journal = {arXiv preprint arXiv:2407.21783},
  year = {2024},
  eprint = {2407.21783},
  archivePrefix = {arXiv},
  primaryClass = {cs.AI},
  doi = {10.48550/arXiv.2407.21783},
  url = {https://arxiv.org/abs/2407.21783}
}

@article{qwen_2024_qwen25,
  author = {Yang, An and Yang, Baosong and Zhang, Beichen and Hui, Binyuan and Zheng, Bo and Yu, Bowen and others},
  title = {{Qwen2.5} Technical Report},
  journal = {arXiv preprint arXiv:2412.15115},
  year = {2024},
  eprint = {2412.15115},
  archivePrefix = {arXiv},
  primaryClass = {cs.CL},
  doi = {10.48550/arXiv.2412.15115},
  url = {https://arxiv.org/abs/2412.15115}
}

@article{jiang_2023_mistral7b,
  author = {Jiang, Albert Q. and Sablayrolles, Alexandre and Mensch, Arthur and Bamford, Chris and Chaplot, Devendra Singh and {de las Casas}, Diego and Bressand, Florian and Lengyel, Gianna and Lample, Guillaume and Saulnier, Lucile and Renard Lavaud, L{\'e}lio and Lachaux, Marie-Anne and Stock, Pierre and {Le Scao}, Teven and Lavril, Thibaut and Wang, Thomas and Lacroix, Timoth{\'e}e and {El Sayed}, William},
  title = {{Mistral 7B}},
  journal = {arXiv preprint arXiv:2310.06825},
  year = {2023},
  eprint = {2310.06825},
  archivePrefix = {arXiv},
  primaryClass = {cs.CL},
  doi = {10.48550/arXiv.2310.06825},
  url = {https://arxiv.org/abs/2310.06825}
}

@misc{mistral_ai_2023_mistral_v02,
  author = {{Mistral AI Team}},
  title = {{Mistral-7B-Instruct-v0.2} Model Card},
  year = {2023},
  howpublished = {Hugging Face model card, \url{https://huggingface.co/mistralai/Mistral-7B-Instruct-v0.2}},
  note = {Accessed 2026-07-28},
  url = {https://huggingface.co/mistralai/Mistral-7B-Instruct-v0.2}
}

@misc{mistral_ai_2024_mistral_v03,
  author = {{Mistral AI Team}},
  title = {{Mistral-7B-Instruct-v0.3} Model Card},
  year = {2024},
  howpublished = {Hugging Face model card, \url{https://huggingface.co/mistralai/Mistral-7B-Instruct-v0.3}},
  url = {https://huggingface.co/mistralai/Mistral-7B-Instruct-v0.3},
  note = {Accessed 2026-07-28}
}

\end{document}